\documentclass{article}
\usepackage{spconf,amsmath,amssymb,graphicx,hyperref}
\usepackage{booktabs}
\usepackage{array}
\newcolumntype{R}[1]{>{\raggedright\arraybackslash}p{#1}}
\usepackage{stfloats}

\newcommand{\MR}{\mathrm{MR}}
\newcommand{\best}[1]{\textbf{#1}}
\newcommand{\hd}[1]{\texttt{#1}}

\title{Miss-Rate-Oriented Candidate Scoring for Human Trajectory
       Prediction}

\name{Suguru Takeno, Kenta Imaizumi, Riku Inoue, Kazuhiko Murasaki, Takashi Sano}
\address{NTT, Inc., Japan \\
         \{suguru.takeno, kenta.imaizumi, riku.inoue, kazuhiko.murasaki, tks.sano\}@ntt.com}

\begin{document}
\ninept
\maketitle

\begin{abstract}
In human trajectory prediction, multiple candidate trajectories are generated to
represent multimodal futures, and each candidate is assigned a score. Existing
scoring methods typically estimate either relative confidence among candidates
or the prediction error itself, rather than the probability that a candidate
will satisfy a given distance threshold. We propose threshold-adaptive candidate
scoring (TACS), which defines the candidate score as its predicted Miss Rate.
TACS models a distribution over the final displacement error (FDE), allowing a
single model to estimate Miss Rate for arbitrary thresholds at inference without
retraining. We evaluate TACS on three human trajectory prediction datasets and
compare it with representative existing scoring methods under a common base
model. Across three datasets and multiple distance thresholds, TACS achieves
the lowest Miss Rate in most cases and remains competitive in the others.
\end{abstract}

\begin{keywords}
human trajectory prediction, multimodal prediction, candidate scoring, miss
rate, uncertainty estimation
\end{keywords}

\section{Introduction}
\label{sec:intro}

\begin{figure}[t]
\centering
\includegraphics[width=\linewidth]{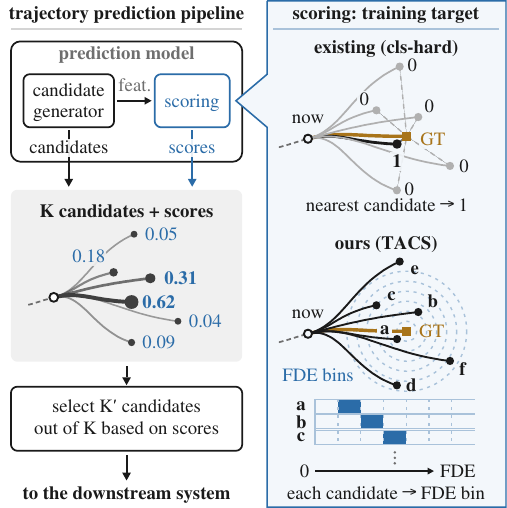}
\caption{Overview of the prediction pipeline and scoring targets.
Left: $K'$ predictions are selected from $K$ candidates based on their scores.
Right: \hd{cls-hard} assigns a positive target only to the candidate nearest
to the ground truth, whereas TACS assigns each candidate to its FDE bin.}
\label{fig:teaser}
\end{figure}

In human trajectory prediction, the sequence of future positions of a pedestrian
on a street or a player in a game is predicted from a sequence of past
positions. Such predictions support applications in robotics, safety monitoring,
and sports analysis. The input includes not only the person's positions but also
those of the people around them and the scene context. Since human motion is
multimodal, in that more than one future can follow the same past, most prior
work predicts several candidates.

In recent years, generative models such as diffusion models and flow matching
have shown strong performance on this task. MID~\cite{mid} was among the
earliest approaches to model the uncertainty of future motion as a diffusion
process. It generated multiple trajectory samples through the reverse process.
LED~\cite{led} reduced the number of reverse-process steps by predicting a
initial state with a learned model, thereby enabling faster generation.
MoFlow~\cite{moflow} replaced diffusion with flow matching and distilled the
generation process into a single step, enabling sample generation in a single
forward pass.

Min-$K$ ADE and min-$K$ FDE are standard metrics for evaluating a set of
trajectory predictions. ADE denotes average displacement error, while FDE
denotes final displacement error. Both measure the minimum error among the $K$
candidate trajectories. These metrics improve whenever at least one candidate is
close to the ground truth, so they mainly evaluate whether the candidate set
covers multiple possible future motions. However, since the ground truth is
unavailable at inference time, it is not known which candidate is most accurate.
A downstream system must therefore decide which candidates to prioritize without
knowing the true future (Fig.~\ref{fig:teaser}, left). For example, a robot
planner or a warning system cannot
treat all candidates equally and must give higher priority to those that are
more likely to occur. Miss Rate~\cite{argoverse,argoverse2,nuscenes,womd}
evaluates whether the retained predictions cover the ground-truth future. It is
the fraction of agents for which none of the predictions ends within a
predefined distance of the ground-truth final position, and lower values are
better. When only a limited number of predictions can be output, the model must
select those that are more likely to occur. A low Miss Rate therefore indicates
that likely future trajectories are prioritized. Thus, trajectory
prediction should be evaluated not only for multimodality but also for whether
likely futures are ranked highly.

Given its importance, Miss Rate has been used to guide prediction selection from
heatmaps~\cite{home}. However, this strategy assumes that the model provides a
spatial distribution. We therefore propose threshold-dependent scoring for a
fixed set of trajectory candidates, applicable regardless of the candidate
generation process. We use MoFlow~\cite{moflow}, a state-of-the-art prediction
model, as our base model.

Our contributions are the following three.

\begin{itemize}
\setlength{\itemsep}{0pt}
\item \textbf{Systematic comparison of existing scoring methods.} We implement
representative scoring methods on a common base model and compare them under the
same experimental setup.
\item \textbf{Threshold-adaptive candidate scoring (TACS).} We propose TACS, a
scoring method that predicts the Miss Rate of each candidate
(Fig.~\ref{fig:teaser}, right). Since Miss Rate is
defined by a distance threshold, directly predicting it requires
the threshold to be fixed at training time. TACS instead learns a distribution
over the FDE, which removes the threshold from the training objective. At
inference, a single trained model yields the predicted Miss Rate for an
arbitrary threshold.
\item \textbf{Comprehensive evaluation across prediction settings.} We evaluate
TACS on three human trajectory prediction datasets. Across all reported thresholds
and every number of retained predictions, from one to all K candidates, TACS
achieves the lowest or a comparable Miss Rate to existing scoring methods.
\end{itemize}

\section{Miss-Rate-Oriented Candidate Scoring}
\label{sec:metric}

\subsection{Problem setting}
\label{ssec:problem}

For each agent, a prediction model generates $K$ candidate trajectories. Scoring
and post-processing select $K'$ of them, and these $K'$ trajectories are
output to the downstream system. We call the $K$ outputs of the model candidates
and the $K'$ selected ones predictions.

Miss Rate is the fraction of agents for which no prediction ends within a fixed
distance of the ground-truth final position. Lower values are better. When every
candidate is output as a prediction, Miss Rate takes the following form.
\begin{equation}
\MR(\tau, K) = \frac{1}{N}\sum_{i=1}^{N}
  \mathbf{1}\!\left[\min_{k=1,\dots,K} e_{ik} > \tau\right]
\label{eq:mr}
\end{equation}
Let $e_{ik}$ be the FDE of candidate $k$ for agent $i$, where $i = 1,\dots,N$.
The indicator $\mathbf{1}[\cdot]$ is one when its condition holds and zero
otherwise.

To evaluate candidate scoring, we measure Miss Rate while varying both the
distance threshold and the number of predictions retained from the $K$
candidates. We denote this metric as follows.
\begin{equation}
\MR(\tau, K' \mid K) = \frac{1}{N}\sum_{i=1}^{N}
  \mathbf{1}\!\left[\min_{k \in S_i} e_{ik} > \tau\right]
\label{eq:mrk}
\end{equation}
Here, $K'$ denotes the number of predictions, and $S_i$ the set of candidate
indices selected for agent $i$. The threshold $\tau$ defines how close a
prediction must be to the ground-truth final position to count as a hit.
Varying $K'$ evaluates how well the scoring method prioritizes useful
candidates when only a subset is retained. At $K'=1$, the metric directly
reflects the quality of the top-scoring candidate; for $1<K'<K$, it measures
whether useful candidates remain prioritized as more are retained. At $K'=K$,
all candidates are retained, so scoring has no effect and (\ref{eq:mrk})
reduces to (\ref{eq:mr}), reflecting the prediction model's coverage. We
evaluate every $K'$ from $1$ to $K$. Because the appropriate hit distance
depends on the application, we also vary $\tau$, using one representative
threshold and its half and double (Sec.~\ref{ssec:setup}).

\subsection{Existing scoring methods}
\label{ssec:existing}

Existing scoring methods estimate quantities other than the probability of a
hit. We group these methods into three families and implement each family on our
base model for comparison.

\textbf{\hd{cls-hard}.} MTP~\cite{mtp}, MultiPath~\cite{multipath},
MultiPath++~\cite{multipathpp}, MTR~\cite{mtr}, ModeSeq~\cite{modeseq} and
TNT~\cite{tnt} belong here. The target assigns one to the single candidate
closest to the ground truth and zero to the rest, so what is estimated is the
probability of being that one candidate among the $K$. It sums to one over the
candidates even when every candidate is far from the ground truth. The value
therefore expresses only the ranking among the candidates. It cannot distinguish
whether one of them is likely to hit or none of them is, and changing the
threshold does not change it.

\textbf{\hd{cls-soft}.} HiVT~\cite{hivt} belongs here. It also defines a target
distribution over the $K$ candidates, but unlike \hd{cls-hard}, the target is
not concentrated on a single candidate. Instead, the target values are
determined from the ADEs so that candidates closer to the ground truth receive
larger values. Because these values are normalized to sum to one, however, they
represent only the relative quality of the candidates. Thus, even when all
candidates are far from the ground truth, \hd{cls-soft} cannot indicate that
none of them is likely to hit.

\textbf{\hd{fde-reg}.} TPCN~\cite{tpcn} belongs here. Unlike \hd{cls-hard} and
\hd{cls-soft}, it does not normalize over the candidate axis. Its target is the
measured FDE of each candidate, so it estimates how far that candidate ends from
the ground truth. Free from the constraint that the values sum to one, it can
express that every candidate is far. A point estimate, however, provides only an
error estimate and does not give the probability of ending within a fixed
distance.

\subsection{Post-processing combined with the scoring}
\label{ssec:post}

When $1 < K' < K$, selecting the top-$K'$ candidates by score may retain
redundant predictions in nearby regions, reducing spatial coverage and
increasing Miss Rate. We therefore consider two post-processing methods that
select candidates based on both scores and relative positions.

\textbf{\hd{greedy-cover}.} MultiPath++~\cite{multipathpp} sums the scores of
candidates within a fixed distance of each candidate and iteratively selects
the candidate with the largest sum until $K'$ are selected. The sum represents
the probability mass covered around the candidate. Because this method requires
additive scores, it cannot be combined with \hd{fde-reg}, which predicts an FDE
point estimate.

\textbf{\hd{nms}.} MTR~\cite{mtr} uses non-maximum suppression
(NMS), which iteratively selects the highest-scoring candidate and removes
nearby candidates within a fixed distance until $K'$ are selected. Unlike
\hd{greedy-cover}, \hd{nms} uses only individual candidate scores; nearby
candidates affect selection only through suppression.

\begin{figure*}[!tb]
\centering
\includegraphics[width=\textwidth]{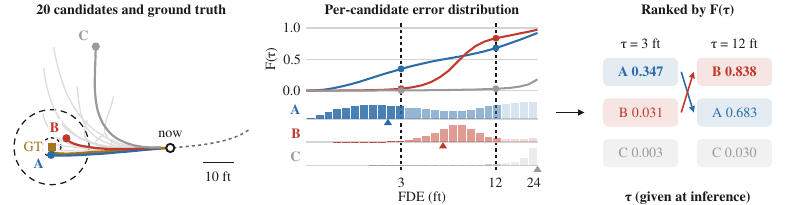}
\caption{Output of the proposed TACS head for one agent in the NBA test split.
Three of the 20 candidates (A, B, C) are shown. Left: the candidate trajectories
and ground truth, with dashed circles of radius 3\,ft and 12\,ft centered at the
ground-truth final position. Middle: the cumulative distributions $F_k(\tau)$
(top) and bin probabilities (bottom) for the three candidates. In both plots,
the horizontal axis is FDE in ft, the vertical dashed lines indicate 3\,ft and
12\,ft, and the triangles mark the candidates' FDEs. Right: candidate rankings
obtained by sorting $F_k(\tau)$ in descending order, with arrows indicating the
pair whose ranks switch between the two thresholds.}
\label{fig:method}
\end{figure*}

\section{Threshold-Adaptive Candidate Scoring}
\label{sec:method}

\subsection{Predicting the Miss Rate of each candidate}
\label{ssec:estimand}

For a given threshold, TACS predicts each candidate's probability of a miss. To
support arbitrary thresholds with one model, TACS represents the FDE as a
discrete distribution. The scoring head assigns each candidate a probability for
each FDE bin. Summing the probabilities up to a threshold gives the probability
of falling within it. Let the candidates be $k = 1,\dots,K$, let $e_k$ be the
FDE of candidate $k$, let $B$ be the number of bins and $\tau_1 < \dots <
\tau_B$ their edges. The last linear layer emits $B+1$ values
$z_{k,1},\dots,z_{k,B+1}$ per candidate, which are normalized over the bin axis.
\begin{equation}
q_{k,b} = \frac{\exp(z_{k,b})}{\sum_{b'} \exp(z_{k,b'})}
\label{eq:softmax}
\end{equation}
\begin{equation}
F_k(\tau) = \sum_{b=1}^{B} q_{k,b}\,\mathbf{1}\!\left[\tau_b \le \tau\right]
\label{eq:cdf}
\end{equation}

Equation~(\ref{eq:softmax}) gives the probability of each bin, while $F_k(\tau)$
in (\ref{eq:cdf}) gives the probability of falling within the threshold $\tau$.
Therefore, $1 - F_k(\tau)$ is the predicted Miss Rate of candidate $k$.
Equation~(\ref{eq:cdf}) sums only the bins whose upper edges are at most $\tau$.
When $\tau$ does not coincide with a bin edge, the sum therefore ends at the
edge immediately below it. The middle of Fig.~\ref{fig:method} illustrates this
output, with the lower part showing (\ref{eq:softmax}) and the upper part
showing (\ref{eq:cdf}). The final bin, represented by the $B+1$-th channel, is
open above and covers all errors larger than the outermost edge $\tau_B$. Every
candidate belongs to one bin, so the $B+1$ outputs in (\ref{eq:softmax}) form a
probability distribution. The bins are not uniformly spaced. Smaller errors are
represented with finer resolution. We divide the warped axis defined by $u =
\tau/(\tau+c)$ into equal intervals and map the resulting split points back to
the error axis to obtain the bin edges. We set $c$ to the middle reported
threshold of each dataset (3\,ft on NBA, 2\,m on ETH-UCY, 14\,px on SDD). This
choice follows a fixed rule rather than a per-dataset adjustment.

\subsection{The cross-entropy over the bins}
\label{ssec:loss}

The TACS scoring head is trained using cross-entropy with the bin containing the
candidate's FDE as the target. Let $\beta(e_k)$ denote the index of the bin
containing the error $e_k$ of candidate $k$. The loss then depends only on the
probability assigned to that bin.
\begin{equation}
\mathcal{L} = -\frac{1}{K}\sum_{k=1}^{K} \log q_{k,\beta(e_k)}
\label{eq:loss}
\end{equation}

There is one loss term for every candidate, so all candidates receive a
gradient. Each term is determined by the probability assigned to the bin
containing that candidate's FDE, allowing even candidates far from the ground
truth to receive a training signal according to their error. A candidate whose
FDE exceeds the outermost edge $\tau_B$ is assigned to the final open bin, so
every candidate is included in the loss. Training requires only the bin
containing $e_k$. The distance threshold used to determine a hit does not appear
in the loss. This allows the threshold to be specified only at inference time.
Our base model also need not be frozen and can be trained jointly with the
scoring head. The head loss is added, with a weighting factor, to the
flow-matching loss of the base model. The head architecture, loss function, and
bin construction remain unchanged.

\subsection{Use at inference}
\label{ssec:inference}

At inference, the application supplies $\tau$, and TACS sums the corresponding
bins to obtain $F_k(\tau)$. Changing $\tau$ requires no retraining. In addition,
because no parametric form is assumed for the distribution, $F_k(\tau)$ can take
an arbitrary shape within the resolution of the bins. The middle of
Fig.~\ref{fig:method} shows an example. The three candidates have cumulative
distributions with different shapes, and their probability ordering changes
between $\tau = 3$\,ft and $\tau = 12$\,ft. In contrast, \hd{cls-hard},
\hd{cls-soft}, and \hd{fde-reg} each emit a single value per candidate and
therefore define only one ordering regardless of the threshold. TACS can instead
produce a different candidate ordering for different thresholds.

\begin{table*}[!tb]
\centering
\caption{$\MR(\tau, 1 \mid 20)$ on the three datasets with the base model frozen.
Lower is better. The last column reports $\MR(\tau, 20 \mid 20)$, where all
candidates are retained and scoring has no effect.}
\label{tab:main}
\setlength{\tabcolsep}{5pt}
\begin{tabular}{@{}llcccccc@{}}
\toprule
dataset & $\tau$ & random & \hd{cls-hard} & \hd{cls-soft} & \hd{fde-reg} &
TACS (ours) & $\MR(\tau, 20 \mid 20)$ \\
\midrule
NBA & 1.5\,ft & 0.9838 & 0.9599 & 0.9565 & 0.9586 & \best{0.9524} & 0.7264 \\
NBA & 3\,ft & 0.9444 & 0.8785 & 0.8718 & 0.8716 & \best{0.8615} & 0.3446 \\
NBA & 6\,ft & 0.8263 & 0.6887 & 0.6818 & 0.6670 & \best{0.6567} & 0.0779 \\
\midrule
ETH-UCY & 1\,m & 0.7381 & 0.4058 & 0.4000 & 0.3880 & \best{0.3797} & 0.0648 \\
ETH-UCY & 2\,m & 0.4328 & 0.1907 & 0.1675 & \best{0.1471} & 0.1516 & 0.0100 \\
ETH-UCY & 4\,m & 0.1054 & 0.0389 & 0.0288 & 0.0287 & \best{0.0256} & 0.0001 \\
\midrule
SDD & 7\,px & 0.9392 & 0.7447 & 0.7436 & 0.7460 & \best{0.7417} & 0.5587 \\
SDD & 14\,px & 0.8846 & 0.6201 & 0.6189 & \best{0.6121} & 0.6134 & 0.2619 \\
SDD & 28\,px & 0.7779 & 0.4179 & 0.4223 & 0.4173 & \best{0.4163} & 0.0861 \\
\bottomrule
\end{tabular}
\end{table*}

\begin{table}[!tb]
\centering
\caption{$\MR(3\,\mathrm{ft}, K' \mid 20)$ on NBA. \hd{$K'$-only} and random
use no post-processing, while the other scoring methods are evaluated with
\hd{nms} and, when applicable, \hd{greedy-cover}. ``+ joint'' denotes TACS with
the base model trained jointly. Lower is better. At $K' = 20$, candidates
are retained and post-processing has no effect.}
\label{tab:kprime}
\setlength{\tabcolsep}{5pt}
\begin{tabular}{@{}lccccc@{}}
\toprule
ordering & \multicolumn{5}{c}{$K'$} \\
\cmidrule(l){2-6}
 & 1 & 3 & 6 & 10 & 20 \\
\midrule
\multicolumn{6}{@{}l}{\textit{no post-processing}} \\
\hd{$K'$-only} & 0.9153 & 0.7696 & 0.6356 & 0.5155 & 0.3446 \\
random & 0.9444 & 0.8458 & 0.7209 & 0.5867 & 0.3446 \\
\midrule
\multicolumn{6}{@{}l}{\textit{with} \hd{nms}} \\
\hd{cls-hard} & 0.8785 & 0.7451 & 0.6158 & 0.4967 & 0.3446 \\
\hd{cls-soft} & 0.8718 & 0.7400 & 0.6095 & 0.4925 & 0.3446 \\
\hd{fde-reg} & 0.8716 & 0.7417 & 0.6112 & 0.4940 & 0.3446 \\
TACS (ours) & 0.8615 & 0.7285 & 0.5980 & 0.4840 & 0.3446 \\
\quad + joint (ours) & \best{0.8583} & \best{0.7240} & \best{0.5938} &
\best{0.4795} & \best{0.3392} \\
\midrule
\multicolumn{6}{@{}l}{\textit{with} \hd{greedy-cover}} \\
\hd{cls-hard} & 0.8740 & 0.7408 & 0.6161 & 0.5001 & 0.3446 \\
\hd{cls-soft} & 0.8720 & 0.7373 & 0.6103 & 0.4962 & 0.3446 \\
TACS (ours) & 0.8657 & 0.7284 & 0.6001 & 0.4883 & 0.3446 \\
\quad + joint (ours) & \best{0.8629} & \best{0.7239} & \best{0.5967} &
\best{0.4843} & \best{0.3392} \\
\bottomrule
\end{tabular}
\end{table}

\section{Experiments}
\label{sec:exp}

\subsection{Experimental setup and comparison methods}
\label{ssec:setup}

We use MoFlow~\cite{moflow}, a flow-matching model that generates 20 candidates
per agent, as our base model. We evaluate on three datasets,
NBA~\cite{nba,grin}, ETH-UCY~\cite{eth,ucy}, and SDD~\cite{sdd}. For
ETH-UCY, we train and evaluate on the five splits eth, hotel, univ,
zara1, and zara2, and report their unweighted average. We use
distance thresholds from prior work (3\,ft~\cite{nba}, 2\,m~\cite{schoeller},
and 14\,px~\cite{sdd_threshold}) and additionally evaluate at half and twice
each threshold.

We compare TACS with three methods described in Sec.~\ref{ssec:existing}.
\hd{cls-hard} corresponds to the confidence used by MTP~\cite{mtp},
MultiPath~\cite{multipath}, MultiPath++~\cite{multipathpp}, MTR~\cite{mtr},
ModeSeq~\cite{modeseq}, and TNT~\cite{tnt}. \hd{cls-soft} corresponds to the
confidence used by HiVT~\cite{hivt}, and \hd{fde-reg} to the FDE regression used
by TPCN~\cite{tpcn}. We include two comparisons without a scoring head.
Random does not impose any ordering, while \hd{$K'$-only} retrains the base
model to generate $K'$ candidates (Table~\ref{tab:kprime}). In
Table~\ref{tab:kprime}, applicable scoring methods are evaluated with both
\hd{nms} and \hd{greedy-cover}, using the threshold (3\,ft) as the
radius.

All scoring methods share a linear map, two attention layers over the candidate
axis, and an MLP, differing only in the final layer. Except for \hd{$K'$-only}
and the ``+ joint'' rows, all experiments use the same frozen base model and
therefore the same 20 candidate trajectories. Table~\ref{tab:main} thus isolates
differences in candidate ordering. We additionally train the base model jointly
with TACS on NBA, as shown by the ``+ joint'' row in Table~\ref{tab:kprime}. The
TACS loss is added to the base model's flow-matching loss. The head is trained
with a learning rate of 5e-3 on NBA and 5e-4 on SDD for 100 epochs, with
checkpoint selection every 10 epochs. On ETH-UCY, we use 1e-5 for 100 epochs and
perform checkpoint selection every epoch. Bin construction is not tuned
separately for each dataset. Following the rule in Sec.~\ref{ssec:estimand}, $c$
is set to the middle reported threshold (3\,ft on NBA, 2\,m on ETH-UCY, and
14\,px on SDD). We use $B = 64$ bins on NBA and $B = 32$ on ETH-UCY and SDD. We
report averages over three random seeds. Checkpoint selection follows the same
procedure as the public implementation of the base model.

\subsection{Comparison over the thresholds}
\label{ssec:thresholds}

Across the three datasets and three thresholds, TACS achieves the lowest Miss
Rate in seven of the nine settings. At the remaining two settings, 2\,m on
ETH-UCY and 14\,px on SDD, its gaps to \hd{fde-reg} are 0.0045 and 0.0013,
respectively. These gaps are smaller than the corresponding standard deviations
of both \hd{fde-reg} (0.0051 and 0.0039) and TACS (0.0142 and 0.0051).
Importantly, the same TACS model is used for all three thresholds of each
dataset, without threshold-specific training.
In contrast, \hd{cls-hard}, \hd{cls-soft}, and \hd{fde-reg} each emit a single
candidate score, so changing the threshold does not change their ordering.
This allows TACS to adapt candidate ranking to the evaluation threshold without
retraining the scoring model.

\subsection{Comparison over the number of predictions}
\label{ssec:kprime}

The number of predictions depends on the downstream application. We therefore
evaluate performance for different numbers of retained predictions, from one
candidate to all 20 candidates. The first row of Table~\ref{tab:kprime},
\hd{$K'$-only}, retrains the base model to generate $K'$ candidates directly
rather than selecting a subset from 20. \hd{$K'$-only} and random use no
post-processing. \hd{fde-reg} cannot be combined with \hd{greedy-cover} because
\hd{greedy-cover} requires probability masses that can be summed across
candidates.

With either \hd{nms} or \hd{greedy-cover}, TACS achieves the lowest Miss Rate
among the frozen scoring methods for every evaluated $K' < 20$. At $K' = 20$,
all frozen scoring methods are equivalent because all 20 candidates are
retained. Joint training with TACS further reduces Miss Rate at every evaluated
$K'$, including $K' = 20$.

To determine whether the gains from joint training with TACS can also be
obtained with other scoring heads, we jointly train the base model with each
alternative. For \hd{cls-hard} and \hd{fde-reg}, $\MR(3\,\mathrm{ft}, 1 \mid
20)$ changes from 0.8785 to 0.8806 and from 0.8716 to 0.8720, respectively.
\hd{cls-soft} slightly improves $\MR(3\,\mathrm{ft}, 1 \mid 20)$ from 0.8718 to
0.8700, but increases $\MR(3\,\mathrm{ft}, 20 \mid 20)$ from 0.3446 to 0.3665.
In contrast, joint training with TACS reduces $\MR(3\,\mathrm{ft}, 1 \mid 20)$
from 0.8615 to 0.8583 and $\MR(3\,\mathrm{ft}, 20 \mid 20)$ from 0.3445 to
0.3392 while keeping min-$K$ FDE nearly unchanged from 0.8802 to 0.8804.

\section{Conclusion}
\label{sec:conclusion}

This paper introduced TACS, which defines each candidate score as its predicted
Miss Rate rather than a generic confidence. Learning a distribution over the FDE
removes the distance threshold from the training objective, allowing a single
model to predict Miss Rate for any threshold supplied at inference. Across three
human trajectory prediction datasets, TACS achieves the lowest Miss Rate in most
threshold settings and remains competitive in the others. It also achieves the
lowest Miss Rate across the evaluated numbers of retained predictions, from a
single prediction to all candidates.

\section{Compliance with Ethical Standards}
This study uses previously collected third-party benchmark datasets, namely NBA
SportVU~\cite{nba}, ETH-UCY~\cite{eth,ucy}, and the Stanford Drone Dataset
(SDD)~\cite{sdd}. The authors did not recruit participants, interact with
human subjects, or collect any new human-subject data. The datasets were used solely
for secondary analysis of trajectory data.
\section{Acknowledgments}
This work was conducted as part of the authors' employment with NTT, Inc.
The authors have no other relevant financial or nonfinancial interests to disclose.

\bibliographystyle{IEEEbib}
\bibliography{refs}

\end{document}